\documentclass{article}

\usepackage[dblblindworkshop, final]{neurips_2026}
\workshoptitle{2nd Workshop on Advances in Representation Learning for Earth Observation}

\usepackage[utf8]{inputenc} 
\usepackage[T1]{fontenc}    
\usepackage{hyperref}       
\usepackage{url}            
\usepackage{booktabs}       
\usepackage{amsfonts}       
\usepackage{nicefrac}       
\usepackage{microtype}      
\usepackage{xcolor}         

\usepackage{multirow}
\usepackage{amssymb}
\usepackage{amsmath}
\usepackage{adjustbox}
\usepackage{float}
\usepackage{subcaption}
\DeclareCaptionLabelFormat{subtablefull}{Table~\thetable#2}
\usepackage{wrapfig}

\title{TARPLE: Target-Aware Semantic Prompt Learning for Few-Shot Object Detection in Remote Sensing}

\author{%
  \textbf{Madeline Anderson}\textsuperscript{1,*} \quad
  \textbf{Miriam Cha}\textsuperscript{2} \quad
  \textbf{Nathaniel Maidel}\textsuperscript{2} \quad
  \textbf{William T. Freeman}\textsuperscript{1} \\
  \textbf{Sara Beery}\textsuperscript{1} \quad
  \textbf{J. Taylor Perron}\textsuperscript{1} \quad
  \textbf{Kerri Cahoy}\textsuperscript{1} \\[3pt]
  \textsuperscript{1}Massachusetts Institute of Technology, Cambridge, MA 02139 \\
  \textsuperscript{2}MIT Lincoln Laboratory, Lexington, MA 02421 \\
  \textsuperscript{*}Corresponding author: \texttt{mloui@mit.edu}
}

\begin{document}

\maketitle

\begin{abstract}

Vision-language models align visual and textual representations, yet prior remote sensing detection methods in low-label settings typically rely on either zero-shot text prompting or visual feature comparisons, rather than jointly leveraging both modalities. We introduce TARget-aware Prompt LEarning (TARPLE), which learns semantic prototypes adapted to target objects using the aligned vision and text encoders of a pretrained VLM for few-shot object detection. We further study richer semantic supervision through object descriptions and find that, while class labels alone perform best, description-based prototypes become increasingly effective with more visual examples. Second, we examine robustness to image degradations common in satellite imagery and find that semantic prototypes remain substantially more stable than visual prototypes. This robustness is associated with improved vision-language alignment, measured by the shift between learned and hand-crafted prompt embeddings relative to target-object images. Across four remote sensing benchmarks, TARPLE consistently improves few-shot detection, with particularly strong gains for fine-grained categories that are difficult to distinguish visually.

\end{abstract}

\section{Introduction}

\begin{wrapfigure}{r}{0.5\textwidth}
    \vspace{-30pt}
    \centering
    \includegraphics[width=0.97\linewidth]{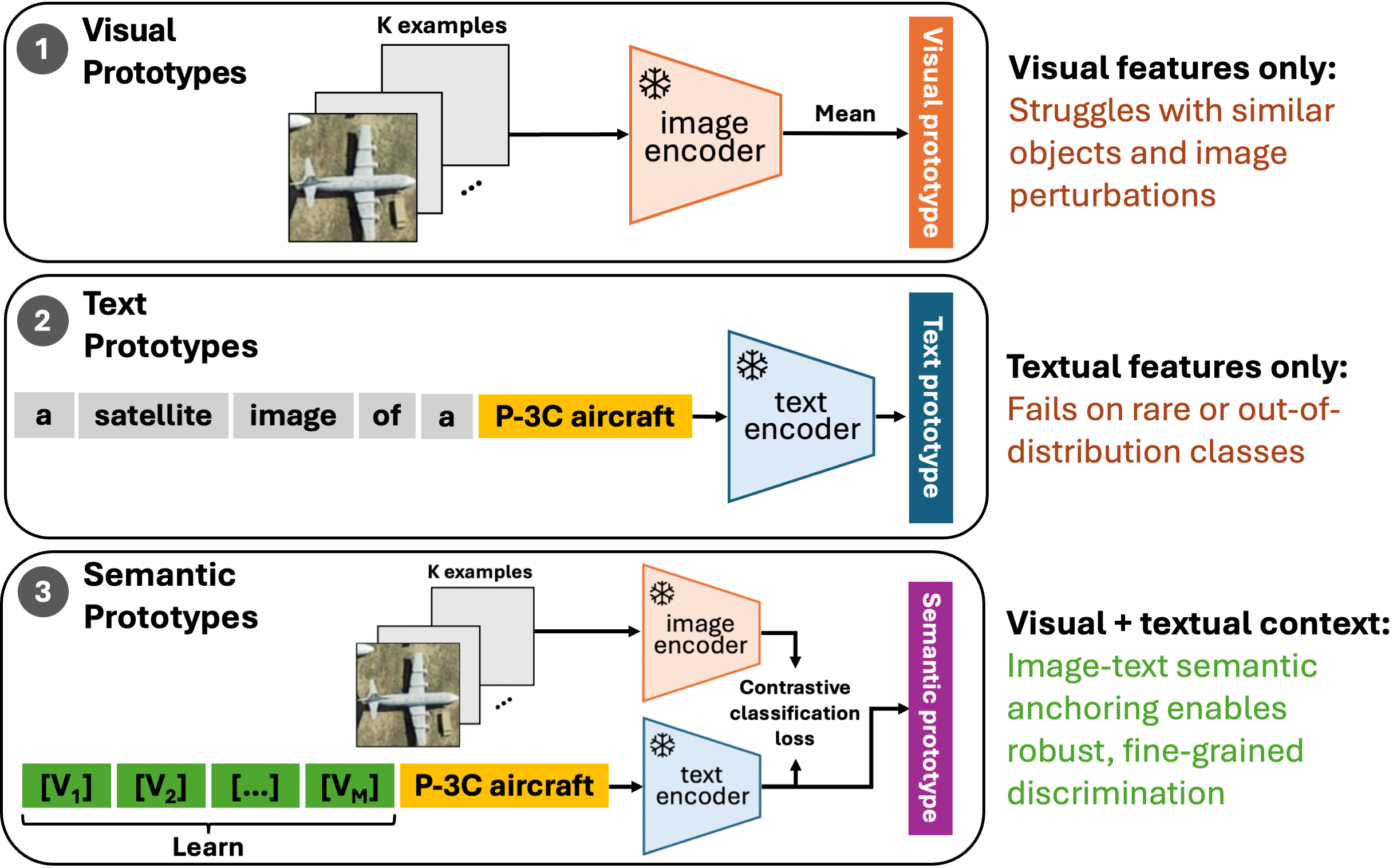}
    \caption{Motivation for semantic prototypes.} 
    \label{fig:motivation}
    \vspace{-10pt}
\end{wrapfigure}
Object detection in remote sensing supports applications ranging from disaster response to infrastructure monitoring \citep{jing2022automatic, gupta2019xbd, paolo2022xview3}, but progress is limited by the scarcity of labeled data. Consequently, effective learning from very few examples is critical. Existing few-shot detectors typically rely on either visual or text features alone \citep{bou2024exploring, gu2021open}. However, vision-only prototypes struggle to distinguish similar objects and are sensitive to image perturbations, while text-only prototypes lack context for rare, domain-specific classes. As illustrated in Figure~\ref{fig:motivation}, we hypothesize that jointly leveraging both visual and textual context with VLMs can provide more robust, fine-grained representations.

We introduce TARget-aware Prompt LEarning (TARPLE), which extends prompt learning—automatically learning effective text prompts—to few-shot object detection using domain-adapted VLMs, localized object crops, and descriptive text, jointly leveraging visual and textual features. Across four benchmarks, TARPLE consistently improves few-shot detection performance. We further study TARPLE's semantic prototypes under richer descriptive supervision and sensor degradations, and find that (1) while simple labels perform best overall, descriptions improve with more examples, and (2) semantic prototypes remain much more stable than visual representations under corruption. We relate this to improved vision-language alignment in the multimodal embedding space. In summary, our contributions are: (1) We introduce TARPLE, which extends prompt learning to few-shot object detection by jointly leveraging visual supervision and textual context through aligned vision and text encoders, while supporting domain adapted VLMs and richer semantic supervision from descriptive text; (2) we demonstrate that TARPLE outperforms various baselines across four remote sensing benchmarks, with particularly strong gains for fine-grained categories; and (3) we analyze semantic prototypes through richer descriptive supervision, robustness to image degradations, and a cosine delta measure of vision-language alignment.


\section{Related Work}

\textbf{Few-Shot Learning.}
Few-shot learning aims to recognize new concepts from limited examples using methods like Bayesian inference \citep{fei2006one, lake2015human} or meta-learning \citep{vanschoren2018meta, santoro2016meta}. Meta-learning approaches include metric learning \citep{snell2017prototypical, vinyals2016matching}, optimization-based methods \citep{finn2017model, nichol2018reptile}, and parameter prediction methods \citep{qiao2018few}.

\textbf{Prompt Learning.}
Prompt learning optimizes text prompts using visual examples rather than relying on hand-crafted text prompts alone. CoOp \citep{zhou2022learning} learns continuous prompts tokens from labeled images using a pretrained VLM, while related approaches optimize discrete vocabulary words \citep{liao2024descriptor} or condition prompts on individual images \citep{zhou2022conditional}. Most prompt-learning methods are limited to image-level classification for general-domain tasks.

\textbf{Object Detection.}
Modern fully-supervised detectors include two-stage \citep{girshick2014rich, lin2017feature}, and single-stage methods \citep{redmon2016you}. Few-shot detection localizes objects from a few examples per class through approaches such as weak supervision \citep{yan2019meta, tang2023detr} and semi-supervision \citep{liu2021unbiased, tang2023semi}, while zero-shot (open-vocabulary) detection requires no target-class examples \citep{zhong2022regionclip, gu2021open, liu2024grounding}. In few-shot remote sensing object detection, prior work combines visual and textual embeddings using separate classifiers and aggregation modules \citep{liu2024multi}; TARPLE instead adapts text prototypes directly to localized object features in the VLM embedding space. Another approach uses visual prototypes from VLM and vision-only encoders, finding DINOv2 \citep{oquab2023dinov2} outperforms CLIP \citep{bou2024exploring}, but leaves the aligned text encoder unused.


\section{Method}
\setlength{\textfloatsep}{10pt plus 1pt minus 1pt}

\begin{figure*}[!t]
    \centering
    \includegraphics[width=0.94\linewidth]{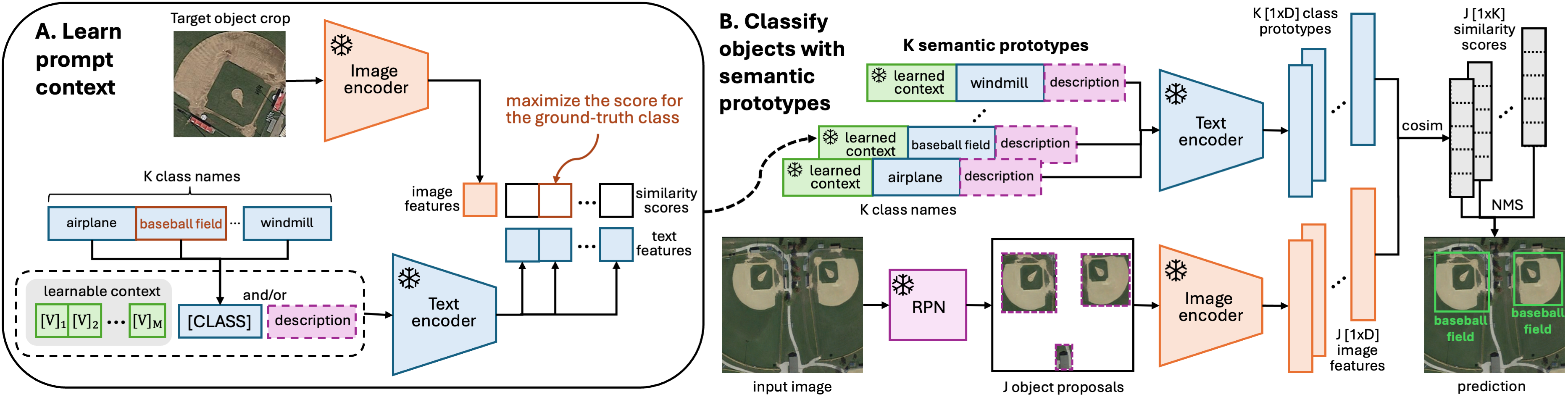}
    \caption{Overview of TARPLE.}
    \label{fig:pipeline}
    \vspace{-1.6mm}
\end{figure*}

TARPLE is an object detection framework using semantic prototypes, illustrated in Figure~\ref{fig:pipeline}. Text prompt embeddings are learned by combining a learnable context with each class name (and optional description) and aligning them with corresponding few-shot target crops using a pretrained VLM (Figure~\ref{fig:pipeline}A). At inference, a region proposal network (RPN) generates object proposals classified by cosine similarity to semantic prototypes, followed by non-maximum suppression (NMS) (Figure~\ref{fig:pipeline}B).

\textbf{Problem Setup.}
We consider a few-shot support set $S = \{(x_i, y_i)\}_{i=1}^{NK}$, where $y_i \in \{1, \dots, K\}$ is the class label and $x_i$ is a localized target object crop. In the $N$-shot setting, each of the $K$ classes contains $N$ examples. Given an input image $I \in \mathbb{R}^{3 \times H \times W}$, the detector predicts bounding boxes $b_i \in \mathbb{R}^4$ and corresponding class labels $c_i \in \{1, \dots, K\}$. 

\textbf{Semantic Prototypes (TARPLE).}
To construct semantic prototypes (Figure~\ref{fig:pipeline}A), TARPLE extends CoOp \cite{zhou2022learning} by incorporating few-shot target crops $S$, domain-adapted VLM encoders, and additional descriptive supervision. We represent the context as $M$ vectors in the continuous token embedding space, $V_{context} = [V]_1...[V]_M$. For class $k$, the context is combined with its class token: $t_k = [V]_1...[V]_M[\text{CLASS}_k].$ Class descriptions may replace or supplement the class label for semantic supervision (Appendix \ref{app:describe}). We then optimize $V_{context}$ using a contrastive classification loss over target crops and corresponding class labels:
$p(y=k|x) = \frac{exp(cos(g(t_k),f(x))/\tau)}{\sum_{j=1}^K exp(cos(g(t_j),f(x))/\tau)}$
where $\tau$ is CLIP's temperature parameter, $g(t)$ is the text embedding, and $f(x)$ is the visual embedding.  

\textbf{Detection.}
After training, the learned prompts are encoded as semantic prototypes $P=[p_1,\ldots,p_K]^\top \in \mathbb{R}^{K\times D}$, where $p_k=g(t_k)$. At inference (Figure~\ref{fig:pipeline}B), the RPN generates $J$ class-agnostic object proposals with VLM visual features $f_i \in \mathbb{R}^{1\times D}$. Each proposal is assigned to the class with highest cosine similarity to $P$:
$sim(f_i,P)=\frac{f_i\cdot P}{||f_i||\:||P||}\in\mathbb{R}^{1\times K}.$

\section{Experiments}

\textbf{Baselines.}
We compare TARPLE against visual-only, text-only, and zero-shot baselines. \textit{Visual prototypes} average visual features from $N$ target examples per class using a pretrained image encoder \citep{bou2024exploring}. \textit{Text prototypes} use the fixed prompt ``a satellite image of a [$\text{CLASS}$]'', embedded by a VLM text encoder. We also compare with Grounding DINO \citep{liu2024grounding}, an open-vocabulary detector, and Gemma-4 \citep{team2024gemma}, a multimodal large language model, which are zero-shot.

\textbf{Implementation Details}
For TARPLE, we use $M=4$ context tokens with \textit{end} class placement. We train for 100 epochs using SGD with batch size 32, a learning rate of $2 \times 10^{-3}$, and a cosine warm-up schedule \citep{zhou2022learning}. We evaluate three random splits for 1, 5, and 10 shots and primarily report mAP50 scores \citep{everingham2010pascal}. Appendix~\ref{app:implementation} has additional implementation details.

\textbf{Datasets.}
We use four remote sensing benchmarks with varying levels of semantic granularity: DIOR~\citep{li2020object}, NWPU VHR-10~\citep{cheng2014multi}, SIMD~\citep{haroon2020multisized}, and MAR20~\citep{wenqi2024mar20}, with additional dataset details in Appendix~\ref{app:datasets}. 
\section{Results}

\setlength{\textfloatsep}{10pt plus 1pt minus 2pt}

\begin{table}[!t]
\centering
\begin{subtable}[H]{0.62\linewidth}
\centering
\fontsize{3}{3.2}\selectfont
\setlength{\tabcolsep}{1.5pt}
\renewcommand{\arraystretch}{1.05}
\caption{Few-shot detection performance (mAP50).}
\label{tab:fewshot_results}
\resizebox{\linewidth}{!}{%
\begin{tabular}{@{}ll@{\hspace{2pt}}cccccccccccc@{}}
\toprule
\multirow[c]{2}{*}{\textbf{Method}} &
\multirow[c]{2}{*}{\textbf{Model}} &
\multicolumn{3}{c}{\textbf{DIOR}} &
\multicolumn{3}{c}{\textbf{NWPU}} &
\multicolumn{3}{c}{\textbf{SIMD}} &
\multicolumn{3}{c}{\textbf{MAR20}} \\
\cmidrule(lr){3-5}\cmidrule(lr){6-8}\cmidrule(lr){9-11}\cmidrule(lr){12-14}
& & \textbf{1} & \textbf{5} & \textbf{10}
& \textbf{1} & \textbf{5} & \textbf{10}
& \textbf{1} & \textbf{5} & \textbf{10}
& \textbf{1} & \textbf{5} & \textbf{10} \\
\midrule
\multirow[c]{5}{*}{Visual Prototype}
& CLIP & 0.197 & 0.242 & 0.248 & 0.366 & 0.434 & 0.477 & 0.115 & 0.211 & 0.230 & 0.119 & 0.201 & 0.228 \\
& RemoteCLIP & 0.216 & 0.258 & 0.262 & 0.434 & 0.479 & 0.495 & 0.109 & 0.184 & 0.198 & 0.066 & 0.095 & 0.110 \\
& GeoRSCLIP & 0.203 & 0.250 & 0.249 & 0.408 & 0.448 & 0.472 & 0.120 & 0.179 & 0.189 & 0.114 & 0.161 & 0.183 \\
& DINOv2 & 0.220 & 0.280 & 0.297 & 0.397 & 0.473 & 0.473 & 0.201 & 0.305 & 0.323 & 0.114 & 0.191 & 0.223 \\
& DINOv3 & 0.169 & 0.247 & 0.261 & 0.415 & 0.468 & 0.486 & 0.193 & 0.325 & 0.341 & 0.140 & 0.229 & 0.289 \\
\midrule
\multirow[c]{3}{*}{\shortstack[l]{Semantic Prototype\\[-3pt](TARPLE)}}
& CLIP & 0.240 & 0.261 & 0.259 & 0.476 & 0.484 & 0.504 & 0.283 & 0.326 & 0.368 & 0.227 & 0.293 & 0.336 \\
& RemoteCLIP & \textbf{0.302} & \textbf{0.302} & \textbf{0.308} & \textbf{0.489} & 0.495 & 0.506 & 0.316 & 0.379 & 0.413 & 0.128 & 0.260 & 0.310 \\
& GeoRSCLIP & 0.268 & 0.284 & 0.285 & \textbf{0.489} & \textbf{0.518} & \textbf{0.527} & \textbf{0.369} & \textbf{0.425} & \textbf{0.448} & \textbf{0.227} & \textbf{0.328} & \textbf{0.393} \\
\bottomrule
\end{tabular}%
}
\end{subtable}
\hfill
\begin{subtable}[H]{0.35\linewidth}
\centering
\scriptsize
\setlength{\tabcolsep}{3pt}
\renewcommand{\arraystretch}{1.05}
\caption{Zero-shot detection performance (mAP50).}
\label{tab:zeroshot_results}
\resizebox{\linewidth}{!}{%
\begin{tabular}{@{}llcccc@{}}
\toprule
\textbf{Method} & \textbf{Model} &
\textbf{DIOR} & \textbf{NWPU} &
\textbf{SIMD} & \textbf{MAR20} \\
\midrule
\multirow[c]{3}{*}{\shortstack[l]{Text\\[-1pt]Prototype}}
& CLIP & 0.269 & 0.460 & 0.244 & \textbf{0.206} \\
& RemoteCLIP & \textbf{0.326} & \textbf{0.513} & 0.190 & 0.009 \\
& GeoRSCLIP & 0.280 & 0.468 & \textbf{0.268} & 0.062 \\
\midrule
\shortstack[l]{Open-Set\\[-3pt]Detector}
& GroundingDINO & 0.034 & 0.116 & 0.128 & 0.029 \\
\shortstack[l]{Multimodal\\[-1pt]LLM}
& Gemma-4 & 0.149 & 0.150 & 0.207 & 0.020 \\
\bottomrule
\end{tabular}%
}
\end{subtable}
\end{table}


\textbf{Few-Shot Object Detection Results.} 
Tables~\ref{tab:fewshot_results} and \ref{tab:zeroshot_results} summarize few-shot and zero-shot performance, comparing TARPLE with visual prototypes, text prototypes, GroundingDINO, and Gemma-4. TARPLE can outperform alternative approaches by leveraging both image and text encoders, adapting pretrained semantic context to target objects. These results suggest that explicitly incorporating semantic information during adaptation is more effective than relying solely on visual features from language-pretrained encoders. Domain-adapted VLMs, particularly GeoRSCLIP, further improve over general-domain CLIP. Gains are largest on fine-grained SIMD and MAR20, with mAP50 improvements of approximately 10\% over visual prototypes and 18\% over zero-shot text prototypes. Qualitative results and ablations are provided in Appendices~\ref{app:results} and \ref{app:ablation}.

\textbf{Descriptive Semantic Supervision.}
We investigate whether richer semantic supervision can improve TARPLE by replacing or supplementing class labels with object descriptions (Appendix \ref{app:describe}). Table~\ref{tab:description_results} reports the best mAP50 across VLM backbones on SIMD and MAR20. Simple class labels perform best overall; adding descriptions provides no additional
\begin{wraptable}{r}{0.52\linewidth}
\vspace{-1pt}
\centering
\setlength{\tabcolsep}{4pt}
\renewcommand{\arraystretch}{1.05}
\caption{Semantic supervision results.}
\label{tab:description_results}
\resizebox{\linewidth}{!}{%
\begin{tabular}{lcccccc}
\toprule
& \multicolumn{3}{c}{\textbf{SIMD}} & \multicolumn{3}{c}{\textbf{MAR20}} \\
\cmidrule(lr){2-4}\cmidrule(lr){5-7}
\textbf{Supervision} & \textbf{1} & \textbf{5} & \textbf{10}
& \textbf{1} & \textbf{5} & \textbf{10} \\
\midrule
Visual prototype    & 0.201 & 0.325 & 0.341 & 0.140 & 0.229 & 0.289 \\
Description only    & 0.271 & 0.361 & 0.370 & 0.080 & 0.302 & 0.361 \\
Label + description & 0.317 & 0.372 & 0.379 & 0.200 & 0.305 & 0.381 \\
Label only          & \textbf{0.369} & \textbf{0.425} & \textbf{0.448}
                    & \textbf{0.227} & \textbf{0.328} & \textbf{0.393} \\
\bottomrule
\end{tabular}%
}
\vspace{-8pt}
\end{wraptable} 
gains. However, when a user can describe a target object but does not know its class name, description-only TARPLE improves substantially from 1 to 5 shots. Even with descriptions alone, TARPLE surpasses the best visual prototype at 5 shots on MAR20 and 1 shot on SIMD. This suggests that descriptions provide weaker class anchors at extremely low shots but become competitive with more examples.

\begin{figure}[t!]
    \centering
    \includegraphics[width=\linewidth]{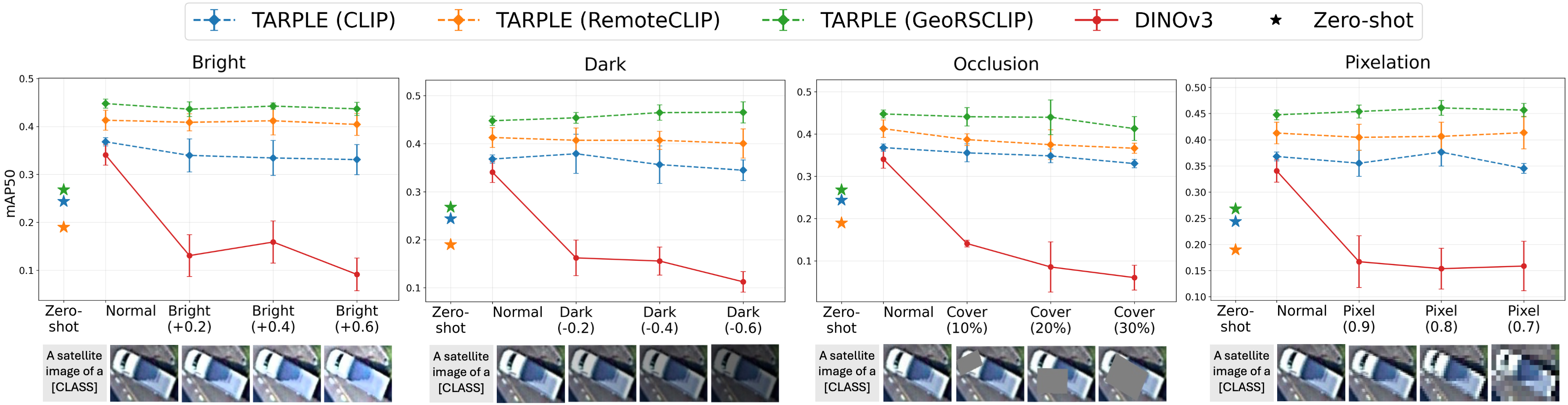}
    \caption{Robustness under synthetic degradation on SIMD with 10 shots.}
    \label{fig:degrade}
\end{figure}

\textbf{Robustness Under Visual Degradation.} In real-world remote sensing, few-shot samples may be degraded by environmental effects or sensor limitations. To evaluate robustness, we apply varying levels of brightness changes, occlusion, and pixelation to SIMD 10-shot support samples, keeping other settings fixed (Appendix~\ref{app:robust}). We compare TARPLE with visual prototypes and zero-shot text prototypes. As shown in Figure~\ref{fig:degrade}, TARPLE remains substantially more stable than visual prototypes across all corruption settings, with performance remaining nearly flat and consistently above zero-shot text prototypes, while DINOv3 performance degrades sharply as degradation increases. This suggests that semantic priors from image-text pretraining help stabilize representations when visual signals are degraded.

\begin{wrapfigure}{r}{0.44\textwidth}
    \vspace{-22pt}
    \centering
    \includegraphics[width=\linewidth]{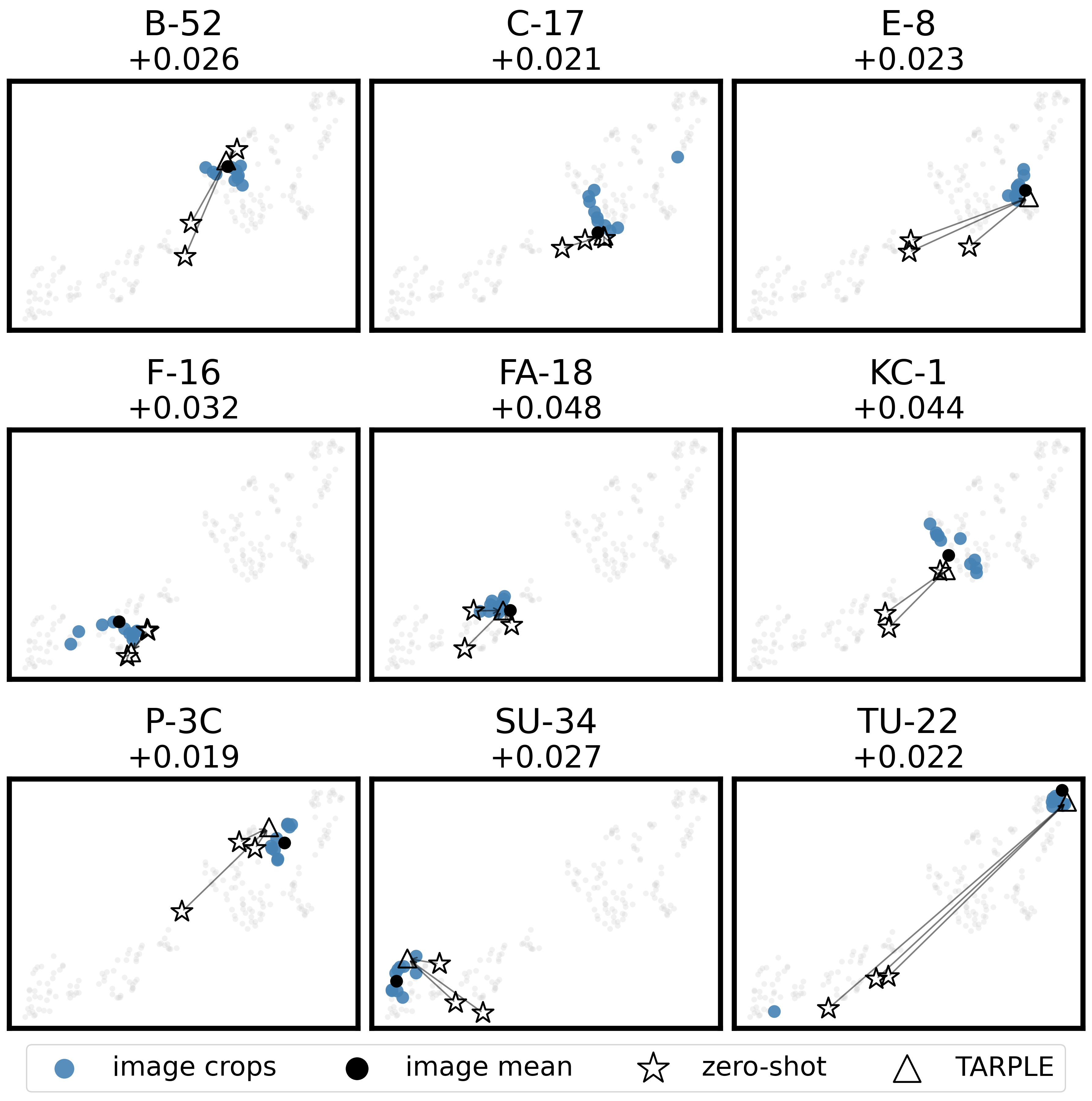}
    \caption{UMAP visualizations on a subset of MAR20 classes for 10 shots.}
    \label{fig:umap_geors}
    \vspace{-17pt}
\end{wrapfigure}
\textbf{Modality Alignment Gap.}
To assess how TARPLE improves vision-language alignment, we measure the reduction in the modality gap between text and image embeddings. 
For each class, we compute the \textit{cosine similarity delta}:
$\Delta \text{Cosim} = \cos\left(v^t_{\text{TARPLE}}, \bar{v}^i\right) - \cos\left(v^t_{\text{ZERO-SHOT}}, \bar{v}^i\right)$,
where $v^t_{\text{TARPLE}}$ is the TARPLE semantic prototype embedding, $v^t_{\text{ZERO-SHOT}}$ is the hand-crafted zero-shot prompt embedding, and $\bar{v}^i$ is the mean image embedding for the k-shot samples in a given class. Figure~\ref{fig:umap_geors} visualizes target images (dots), TARPLE prompts (triangles), and hand-crafted prompts (stars) in UMAP space. TARPLE prompts consistently shift closer to image embeddings, yielding positive cosine deltas across all classes and suggesting that continuous learned prompts adapt more effectively to target data than fixed hand-crafted prompts. Appendix~\ref{app:gap} provides additional details and insights.


\section{Conclusion}
We revisit few-shot remote sensing object detection through vision-language models and introduce TARget-aware Prompt LEarning (TARPLE), which learns semantic prototypes by leveraging both image and text encoders. Across four benchmarks, TARPLE outperforms most vision-only and text-only baselines, with strong gains for fine-grained categories and greater robustness to visual corruptions. Cosine-delta analysis further shows that learned prompts align better with target image features than hand-crafted prompts. Future work will extend TARPLE to additional sensor modalities.

\section{Acknowledgement}
Research was sponsored by the Department of the Air Force Artificial Intelligence Accelerator and was accomplished under Cooperative Agreement Number FA8750-19-2-1000. The views and conclusions contained in this document are those of the authors and should not be interpreted as representing the official policies, either expressed or implied, of the Department of the Air Force or the U.S. Government. The U.S. Government is authorized to reproduce and distribute reprints for Government purposes notwithstanding any copyright notation herein.

\bibliographystyle{plainnat}
\bibliography{references}

@article{zhou2022learning,
  title={Learning to prompt for vision-language models},
  author={Zhou, Kaiyang and Yang, Jingkang and Loy, Chen Change and Liu, Ziwei},
  journal={International journal of computer vision},
  volume={130},
  number={9},
  pages={2337--2348},
  year={2022},
  publisher={Springer}
}

@inproceedings{bou2024exploring,
  title={Exploring robust features for few-shot object detection in satellite imagery},
  author={Bou, Xavier and Facciolo, Gabriele and Von Gioi, Rafael Grompone and Morel, Jean-Michel and Ehret, Thibaud},
  booktitle={Proceedings of the IEEE/CVF Conference on Computer Vision and Pattern Recognition},
  pages={430--439},
  year={2024}
}

@article{li2020object,
  title={Object detection in optical remote sensing images: A survey and a new benchmark},
  author={Li, Ke and Wan, Gang and Cheng, Gong and Meng, Liqiu and Han, Junwei},
  journal={ISPRS journal of photogrammetry and remote sensing},
  volume={159},
  pages={296--307},
  year={2020},
  publisher={Elsevier}
}

@article{haroon2020multisized,
  title={Multisized object detection using spaceborne optical imagery},
  author={Haroon, Muhammad and Shahzad, Muhammad and Fraz, Muhammad Moazam},
  journal={IEEE Journal of Selected Topics in Applied Earth Observations and Remote Sensing},
  volume={13},
  pages={3032--3046},
  year={2020},
  publisher={IEEE}
}

@article{wenqi2024mar20,
  title={MAR20: A benchmark for military aircraft recognition in remote sensing images},
  author={Wenqi, YU and Gong, Cheng and Meijun, Wang and Yanqing, Yao and Xingxing, Xie and Xiwen, Yao and Junwei, Han},
  journal={National Remote Sensing Bulletin},
  volume={27},
  number={12},
  pages={2688--2696},
  year={2024},
  publisher={National Remote Sensing Bulletin}
}

@article{cheng2014multi,
  title={Multi-class geospatial object detection and geographic image classification based on collection of part detectors},
  author={Cheng, Gong and Han, Junwei and Zhou, Peicheng and Guo, Lei},
  journal={ISPRS Journal of Photogrammetry and Remote Sensing},
  volume={98},
  pages={119--132},
  year={2014},
  publisher={Elsevier}
}

@inproceedings{girshick2014rich,
  title={Rich feature hierarchies for accurate object detection and semantic segmentation},
  author={Girshick, Ross and Donahue, Jeff and Darrell, Trevor and Malik, Jitendra},
  booktitle={Proceedings of the IEEE conference on computer vision and pattern recognition},
  pages={580--587},
  year={2014}
}

@inproceedings{lin2017feature,
  title={Feature pyramid networks for object detection},
  author={Lin, Tsung-Yi and Doll{\'a}r, Piotr and Girshick, Ross and He, Kaiming and Hariharan, Bharath and Belongie, Serge},
  booktitle={Proceedings of the IEEE conference on computer vision and pattern recognition},
  pages={2117--2125},
  year={2017}
}

@inproceedings{redmon2016you,
  title={You only look once: Unified, real-time object detection},
  author={Redmon, Joseph and Divvala, Santosh and Girshick, Ross and Farhadi, Ali},
  booktitle={Proceedings of the IEEE conference on computer vision and pattern recognition},
  pages={779--788},
  year={2016}
}

@article{fei2006one,
  title={One-shot learning of object categories},
  author={Fei-Fei, Li and Fergus, Robert and Perona, Pietro},
  journal={IEEE transactions on pattern analysis and machine intelligence},
  volume={28},
  number={4},
  pages={594--611},
  year={2006},
  publisher={IEEE}
}

@article{lake2015human,
  title={Human-level concept learning through probabilistic program induction},
  author={Lake, Brenden M and Salakhutdinov, Ruslan and Tenenbaum, Joshua B},
  journal={Science},
  volume={350},
  number={6266},
  pages={1332--1338},
  year={2015},
  publisher={American Association for the Advancement of Science}
}

@inproceedings{finn2017model,
  title={Model-agnostic meta-learning for fast adaptation of deep networks},
  author={Finn, Chelsea and Abbeel, Pieter and Levine, Sergey},
  booktitle={International conference on machine learning},
  pages={1126--1135},
  year={2017},
  organization={PMLR}
}

@inproceedings{santoro2016meta,
  title={Meta-learning with memory-augmented neural networks},
  author={Santoro, Adam and Bartunov, Sergey and Botvinick, Matthew and Wierstra, Daan and Lillicrap, Timothy},
  booktitle={International conference on machine learning},
  pages={1842--1850},
  year={2016},
  organization={PMLR}
}

@article{snell2017prototypical,
  title={Prototypical networks for few-shot learning},
  author={Snell, Jake and Swersky, Kevin and Zemel, Richard},
  journal={Advances in neural information processing systems},
  volume={30},
  year={2017}
}

@article{vinyals2016matching,
  title={Matching networks for one shot learning},
  author={Vinyals, Oriol and Blundell, Charles and Lillicrap, Timothy and Wierstra, Daan and others},
  journal={Advances in neural information processing systems},
  volume={29},
  year={2016}
}

@article{vanschoren2018meta,
  title={Meta-learning: A survey},
  author={Vanschoren, Joaquin},
  journal={arXiv preprint arXiv:1810.03548},
  year={2018}
}

@article{nichol2018reptile,
  title={Reptile: a scalable metalearning algorithm},
  author={Nichol, Alex and Schulman, John},
  journal={arXiv preprint arXiv:1803.02999},
  volume={2},
  number={3},
  pages={4},
  year={2018}
}

@inproceedings{qiao2018few,
  title={Few-shot image recognition by predicting parameters from activations},
  author={Qiao, Siyuan and Liu, Chenxi and Shen, Wei and Yuille, Alan L},
  booktitle={Proceedings of the IEEE conference on computer vision and pattern recognition},
  pages={7229--7238},
  year={2018}
}

@inproceedings{liao2024descriptor,
  title={Descriptor and word soups: Overcoming the parameter efficiency accuracy tradeoff for out-of-distribution few-shot learning},
  author={Liao, Christopher and Tsiligkaridis, Theodoros and Kulis, Brian},
  booktitle={Proceedings of the IEEE/CVF Conference on Computer Vision and Pattern Recognition},
  pages={27015--27025},
  year={2024}
}

@inproceedings{zhong2022regionclip,
  title={Regionclip: Region-based language-image pretraining},
  author={Zhong, Yiwu and Yang, Jianwei and Zhang, Pengchuan and Li, Chunyuan and Codella, Noel and Li, Liunian Harold and Zhou, Luowei and Dai, Xiyang and Yuan, Lu and Li, Yin and others},
  booktitle={Proceedings of the IEEE/CVF conference on computer vision and pattern recognition},
  pages={16793--16803},
  year={2022}
}

@article{gu2021open,
  title={Open-vocabulary object detection via vision and language knowledge distillation},
  author={Gu, Xiuye and Lin, Tsung-Yi and Kuo, Weicheng and Cui, Yin},
  journal={arXiv preprint arXiv:2104.13921},
  year={2021}
}

@inproceedings{yan2019meta,
  title={Meta r-cnn: Towards general solver for instance-level low-shot learning},
  author={Yan, Xiaopeng and Chen, Ziliang and Xu, Anni and Wang, Xiaoxi and Liang, Xiaodan and Lin, Liang},
  booktitle={Proceedings of the IEEE/CVF international conference on computer vision},
  pages={9577--9586},
  year={2019}
}

@article{liu2021unbiased,
  title={Unbiased teacher for semi-supervised object detection},
  author={Liu, Yen-Cheng and Ma, Chih-Yao and He, Zijian and Kuo, Chia-Wen and Chen, Kan and Zhang, Peizhao and Wu, Bichen and Kira, Zsolt and Vajda, Peter},
  journal={arXiv preprint arXiv:2102.09480},
  year={2021}
}

@inproceedings{radford2021learning,
  title={Learning transferable visual models from natural language supervision},
  author={Radford, Alec and Kim, Jong Wook and Hallacy, Chris and Ramesh, Aditya and Goh, Gabriel and Agarwal, Sandhini and Sastry, Girish and Askell, Amanda and Mishkin, Pamela and Clark, Jack and others},
  booktitle={International conference on machine learning},
  pages={8748--8763},
  year={2021},
  organization={PmLR}
}

@article{oquab2023dinov2,
  title={Dinov2: Learning robust visual features without supervision},
  author={Oquab, Maxime and Darcet, Timoth{\'e}e and Moutakanni, Th{\'e}o and Vo, Huy and Szafraniec, Marc and Khalidov, Vasil and Fernandez, Pierre and Haziza, Daniel and Massa, Francisco and El-Nouby, Alaaeldin and others},
  journal={arXiv preprint arXiv:2304.07193},
  year={2023}
}

@inproceedings{liu2024grounding,
  title={Grounding dino: Marrying dino with grounded pre-training for open-set object detection},
  author={Liu, Shilong and Zeng, Zhaoyang and Ren, Tianhe and Li, Feng and Zhang, Hao and Yang, Jie and Jiang, Qing and Li, Chunyuan and Yang, Jianwei and Su, Hang and others},
  booktitle={European conference on computer vision},
  pages={38--55},
  year={2024},
  organization={Springer}
}

@article{liu2024multi,
  title={Multi-modal prototypes for few-shot object detection in remote sensing images},
  author={Liu, Yanxing and Pan, Zongxu and Yang, Jianwei and Zhou, Peiling and Zhang, Bingchen},
  journal={Remote Sensing},
  volume={16},
  number={24},
  pages={4693},
  year={2024},
  publisher={MDPI}
}

@article{liu2024remoteclip,
  title={Remoteclip: A vision language foundation model for remote sensing},
  author={Liu, Fan and Chen, Delong and Guan, Zhangqingyun and Zhou, Xiaocong and Zhu, Jiale and Ye, Qiaolin and Fu, Liyong and Zhou, Jun},
  journal={IEEE Transactions on Geoscience and Remote Sensing},
  volume={62},
  pages={1--16},
  year={2024},
  publisher={IEEE}
}

@article{zhang2024rs5m,
  title={RS5M and GeoRSCLIP: A large-scale vision-language dataset and a large vision-language model for remote sensing},
  author={Zhang, Zilun and Zhao, Tiancheng and Guo, Yulong and Yin, Jianwei},
  journal={IEEE Transactions on Geoscience and Remote Sensing},
  volume={62},
  pages={1--23},
  year={2024},
  publisher={IEEE}
}

@inproceedings{Girshick2015FastR,
  title={Fast R-CNN},
  author={Ross B. Girshick},
  year={2015},
  url={https://api.semanticscholar.org/CorpusID:206770307}
}

@article{xia2017dota,
  title={DOTA: A Large-Scale Dataset for Object Detection in Aerial Images},
  author={Gui-Song Xia and Xiang Bai and Jian Ding and Zhen Zhu and Serge J. Belongie and Jiebo Luo and Mihai Datcu and Marcello Pelillo and Liangpei Zhang},
  journal={2018 IEEE/CVF Conference on Computer Vision and Pattern Recognition},
  year={2017},
  pages={3974-3983},
  url={https://api.semanticscholar.org/CorpusID:32378562}
}

@inproceedings{tang2023detr,
  title={Detr with additional global aggregation for cross-domain weakly supervised object detection},
  author={Tang, Zongheng and Sun, Yifan and Liu, Si and Yang, Yi},
  booktitle={Proceedings of the IEEE/CVF Conference on Computer Vision and Pattern Recognition},
  pages={11422--11432},
  year={2023}
}

@article{tang2023semi,
  title={Semi-supervised few-shot object detection via adaptive pseudo labeling},
  author={Tang, Yingbo and Cao, Zhiqiang and Yang, Yuequan and Liu, Jierui and Yu, Junzhi},
  journal={IEEE Transactions on Circuits and Systems for Video Technology},
  volume={34},
  number={4},
  pages={2151--2165},
  year={2023},
  publisher={IEEE}
}

@article{gupta2019xbd,
  title={xbd: A dataset for assessing building damage from satellite imagery},
  author={Gupta, Ritwik and Hosfelt, Richard and Sajeev, Sandra and Patel, Nirav and Goodman, Bryce and Doshi, Jigar and Heim, Eric and Choset, Howie and Gaston, Matthew},
  journal={arXiv preprint arXiv:1911.09296},
  year={2019}
}

@article{paolo2022xview3,
  title={xview3-sar: Detecting dark fishing activity using synthetic aperture radar imagery},
  author={Paolo, Fernando and Lin, Tsu-ting Tim and Gupta, Ritwik and Goodman, Bryce and Patel, Nirav and Kuster, Daniel and Kroodsma, David and Dunnmon, Jared},
  journal={Advances in Neural Information Processing Systems},
  volume={35},
  pages={37604--37616},
  year={2022}
}

@article{jing2022automatic,
  title={Automatic extraction of damaged houses by earthquake based on improved YOLOv5: A case study in Yangbi},
  author={Jing, Yafei and Ren, Yuhuan and Liu, Yalan and Wang, Dacheng and Yu, Linjun},
  journal={Remote Sensing},
  volume={14},
  number={2},
  pages={382},
  year={2022},
  publisher={MDPI}
}

@article{team2024gemma,
  title={Gemma: Open models based on gemini research and technology},
  author={Team, Gemma and Mesnard, Thomas and Hardin, Cassidy and Dadashi, Robert and Bhupatiraju, Surya and Pathak, Shreya and Sifre, Laurent and Rivi{\`e}re, Morgane and Kale, Mihir Sanjay and Love, Juliette and others},
  journal={arXiv preprint arXiv:2403.08295},
  year={2024}
}

@inproceedings{zhou2022conditional,
  title={Conditional prompt learning for vision-language models},
  author={Zhou, Kaiyang and Yang, Jingkang and Loy, Chen Change and Liu, Ziwei},
  booktitle={Proceedings of the IEEE/CVF conference on computer vision and pattern recognition},
  pages={16816--16825},
  year={2022}
}

@article{simeoni2025dinov3,
  title={Dinov3},
  author={Sim{\'e}oni, Oriane and Vo, Huy V and Seitzer, Maximilian and Baldassarre, Federico and Oquab, Maxime and Jose, Cijo and Khalidov, Vasil and Szafraniec, Marc and Yi, Seungeun and Ramamonjisoa, Micha{\"e}l and others},
  journal={arXiv preprint arXiv:2508.10104},
  year={2025}
}

@article{everingham2010pascal,
  title={The pascal visual object classes (voc) challenge},
  author={Everingham, Mark and Van Gool, Luc and Williams, Christopher KI and Winn, John and Zisserman, Andrew},
  journal={International journal of computer vision},
  volume={88},
  number={2},
  pages={303--338},
  year={2010},
  publisher={Springer}
}

@article{chen2019mmdetection,
  title={MMDetection: Open mmlab detection toolbox and benchmark},
  author={Chen, Kai and Wang, Jiaqi and Pang, Jiangmiao and Cao, Yuhang and Xiong, Yu and Li, Xiaoxiao and Sun, Shuyang and Feng, Wansen and Liu, Ziwei and Xu, Jiarui and others},
  journal={arXiv preprint arXiv:1906.07155},
  year={2019}
}

@article{paszke2019pytorch,
  title={Pytorch: An imperative style, high-performance deep learning library},
  author={Paszke, Adam and Gross, Sam and Massa, Francisco and Lerer, Adam and Bradbury, James and Chanan, Gregory and Killeen, Trevor and Lin, Zeming and Gimelshein, Natalia and Antiga, Luca and others},
  journal={Advances in neural information processing systems},
  volume={32},
  year={2019}
}

\appendix
\clearpage

\section{Additional Implementation Details}
\label{app:implementation}

\textbf{Environment and Hardware.}
Experiments used Python 3.9.19, PyTorch 2.0.1 \cite{paszke2019pytorch} with CUDA 11.7, and MMDetection 2.28.2 \cite{chen2019mmdetection}. DINOv3 experiments were run separately with Python 3.11+. Training and inference used an NVIDIA Volta V100 GPU on a 64-bit x86-64 Linux system.

\textbf{Training Details.}
Training samples are normalized without augmentation. For visual prototypes, for each class $c_k$ with $N$ examples, we average the visual patch embeddings of its target objects and normalize the result: $p_k = \frac{\hat{p}_k}{||\hat{p}_k||_2}, \text{where } \hat{p}_k=\frac{\sum_{n=1}^N \hat{f}_{k,n}}{N}.$ Here, $\hat{f}{k,n}$ is the average patch embedding within the bounding box of the $n^{th}$ object in class $k$. We also construct 200 background prototypes using K-Means on randomly sampled non-overlapping background crops \cite{bou2024exploring}.

\textbf{Detection Settings.}
All prototype-based experiments use Faster R-CNN \cite{Girshick2015FastR} trained on DOTA \cite{xia2017dota} to generate class-agnostic object proposals. We use an object proposal confidence threshold of $0.01$, a final detection confidence threshold of $0.5$, and non-maximum suppression (NMS) with an IoU threshold of $0.2$, following \cite{bou2024exploring}.

\textbf{Backbone Compatibility.}
Prototype variants use different pretrained backbones depending on encoder availability. CLIP \cite{radford2021learning}, RemoteCLIP \cite{liu2024remoteclip}, and GeoRSCLIP \cite{zhang2024rs5m} provide both image and text encoders and therefore support visual, text, and semantic prototypes. DINOv2 \cite{oquab2023dinov2} and DINOv3 \cite{simeoni2025dinov3} provide only visual encoders and are therefore used only for visual prototypes. GroundingDINO \cite{liu2024grounding} and Gemma-4 \cite{team2024gemma} are evaluated separately as zero-shot detection baselines.


\section{Additional Dataset Details}
\label{app:datasets}
Table \ref{tab:dataset_overview} summarizes the datasets used in our experiments, including their object classes, numbers of images and annotations, and class granularity (coarse, medium, or fine). DIOR and NWPU consist of coarse-grained classes (e.g., ``airplane'', ``vehicle'', ``stadium'') with relatively large visual class distinctions. SIMD introduces moderate granularity with more specific categories such as ``bus'', ``van'', ``fighter'', and ``helicopter''. MAR20 represents a fine-grained setting with 20 aircraft variants (e.g., ``F-16'', ``C-130'', ``B-52''), requiring increased discrimination between classes.

\begin{table}[H]
\centering
\footnotesize
\caption{Overview of remote sensing object detection datasets, ordered by increasing semantic granularity.}
\label{tab:dataset_overview}
\renewcommand{\arraystretch}{1.2}
\resizebox{\textwidth}{!}{%
\begin{tabular}{lcp{7cm}ccc}
\toprule
\textbf{Dataset} & \textbf{\# Classes} & \textbf{Classes} &
\textbf{\# Images} & \textbf{\# Annotations} & \textbf{Granularity} \\
\midrule
DIOR & 20 &
airplane, airport, baseball field, basketball court, bridge, chimney, dam,
expressway service area, expressway toll station, golf field, ground track field,
harbor, overpass, ship, stadium, storage tank, tennis court, train station,
vehicle, windmill &
17,402 & 38,320 & Coarse-grained \\

NWPU & 10 &
airplane, baseball diamond, basketball court, bridge, ground track field,
harbor, ship, storage tank, tennis court, vehicle &
650 & 3,896 & Coarse-grained \\

SIMD & 15 &
airliner, boat, bus, car, chartered, fighter, helicopter, long vehicle,
other, propeller, pushback truck, stair truck, trainer, truck, van &
5,000 & 45,310 & Medium-grained \\

MAR20 & 20 &
B-1B, B-52, C-130, C-17, C-5, E-3, E-8, F-15, F-16, F-22, FA-18,
KC-1, KC-135, P-3C, SU-24, SU-34, SU-35, TU-160, TU-22, TU-95 &
3,842 & 22,341 & Fine-grained \\
\bottomrule
\end{tabular}%
}
\end{table}

\section{Qualitative Results}
\label{app:results}

\begin{figure}[H]
    \centering
    \includegraphics[width=0.95\linewidth]{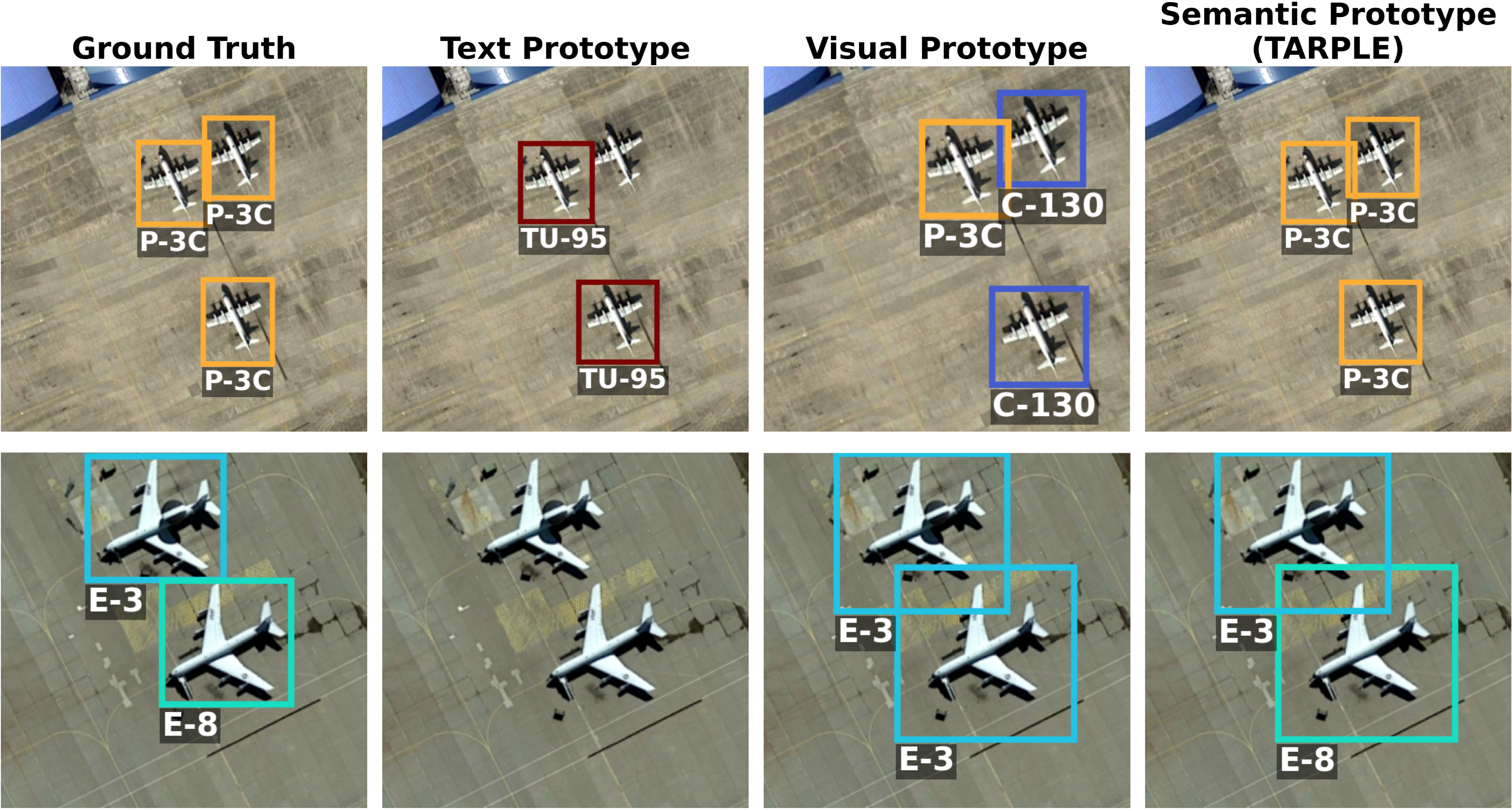}
    \caption{Qualitative examples of fine-grained aircraft detection on MAR20.
}
    \label{fig:qual}
\end{figure}

Figure \ref{fig:qual} shows qualitative examples of visually similar aircraft classes in MAR20. Visual prototypes confuse aircraft with subtle differences, misclassifying P-3C as C-130 and E-8 as E-3. Although P-3C and C-130 are both four-engine turboprops, the P-3C has a slimmer fuselage, while the C-130 has a broader body and rear cargo ramp. E-3 and E-8 share Boeing 707-derived airframes, but only the E-3 has a top-mounted rotodome. TARPLE correctly distinguishes both pairs.




\section{Descriptive Semantic Supervision Details}
\label{app:describe}
To replace or supplement class labels with descriptive context of object classes, we use the following tokens during training and inference with TARPLE: (1) for label only, $t_k = [V]_1...[V]_M[\text{CLASS}_k]$ (the original setting), (2) for description only, $t_k = [V]_1...[V]_M[\text{description}_k]$, and (3) for label and description, $t_k = [V]_1...[V]_M[\text{CLASS}_k][\text{description}_k]$. 

Class descriptions are approximately 20 words or fewer and describe visible features of each object. In SIMD, examples of descriptions are (1) bus: "a long passenger road vehicle with a large enclosed body and many windows" and (2) truck: "a large road vehicle with a cargo bed or box-shaped rear section". In MAR20, examples of descriptions are: (1) TU-160: "An aircraft with large variable-sweep wings, four rear-mounted jet engines, a long narrow streamlined fuselage, and one swept vertical tail" and (2) FA-18:  "An aircraft with swept trapezoidal wings, two rear-mounted jet engines, a broad pointed fuselage, and two outward-angled vertical tails".

\section{Robustness Experiment Details}
\label{app:robust}
\begin{figure}[H]
    \centering
    \includegraphics[width=0.95\linewidth]{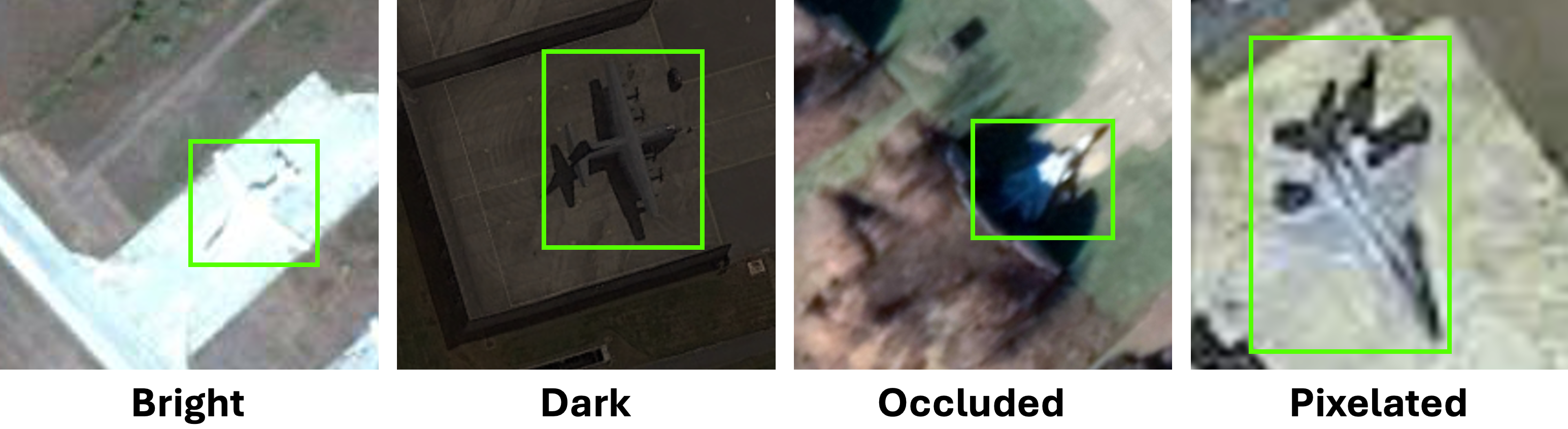}
    \caption{Examples of degraded target objects from MAR20.}
    \label{fig:real_examples}
\end{figure}

Figure~\ref{fig:real_examples} shows examples of image degradations from the MAR20 dataset. We synthetically degrade support samples using the following settings: For brightness and darkness variation, we increase or decrease image gain by 0.2, 0.4, and 0.6. For occlusion, we randomly generate opaque boxes covering 10\%, 20\%, and 30\% of the target bounding box. For pixelation, we down-sample targets to 0.9, 0.8, and 0.7 of their original resolution. We evaluate TARPLE and text prototypes using CLIP, RemoteCLIP, and GeoRSCLIP, along with DINOv3 for visual prototypes, across all degradation levels on SIMD with 10 shots over three splits. Apart from degrading the training samples, all other experimental settings remain unchanged.

\section{Modality Gap Experiment Details}
\label{app:gap}
\begin{figure}[H]
    \centering
    \includegraphics[width=0.9\linewidth]{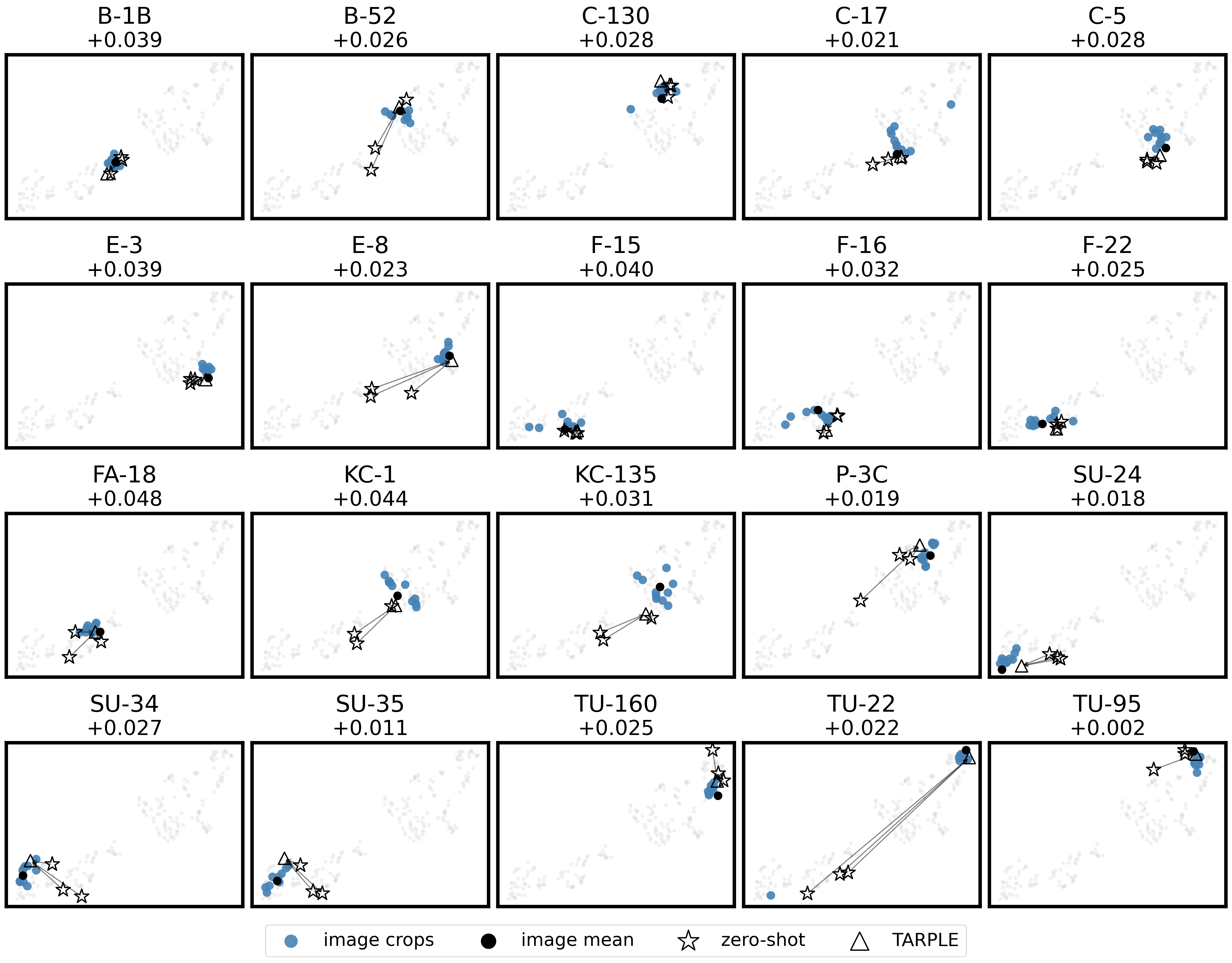}
    \caption{UMAP visualization on the MAR20 dataset showing positive cosine similarity delta scores.}
    \label{fig:umap_all}
\end{figure}

For the modality-gap alignment analysis, we compare TARPLE prompts against three hand-crafted zero-shot prompts: ``an image of a [CLASS],'' ``a satellite image of a [CLASS],'' and ``an aerial photo of a [CLASS].'' The UMAP visualization (Figure~\ref{fig:umap_all}) shows embeddings for all MAR20 classes, with target image embeddings and class means shown as circles, TARPLE semantic prompts as triangles, and hand-crafted prompts as stars. TARPLE prompts consistently move closer to the image embeddings, as reflected by positive cosine similarity deltas across all classes. 


\section{Ablation Studies}
\label{app:ablation}

We conduct ablations on the same 10-shot splits and CLIP models across all four datasets. We compare \textit{middle} and \textit{end} class-token placement and context lengths $M \in \{4,8,16\}$, using a unified context shared across classes \cite{zhou2022learning}. Table~\ref{tab:coop_ablations} shows that \textit{end} placement performs best on three of four datasets, while context length has a smaller effect, with shorter contexts generally performing better. We also evaluate random flip and crop augmentations. Table~\ref{tab:coop_aug} shows that augmentation slightly reduces overall performance, suggesting that in low-shot settings, perturbations may alter learned prototypes rather than improve generalization.

\begin{table}[H]
\centering

\begin{subtable}[H]{0.5\linewidth}
\centering
\setlength{\tabcolsep}{3.5pt}
\renewcommand{\arraystretch}{1.1}
\caption{Effect of context length and class token placement on average mAP50 with 10 shots.}
\label{tab:coop_ablations}
\resizebox{\linewidth}{!}{%
\begin{tabular}{ll|cccc|c}
\toprule
\begin{tabular}[c]{@{}l@{}}\textbf{Class}\\\textbf{Placement}\end{tabular} &
\begin{tabular}[c]{@{}l@{}}\textbf{Context}\\\textbf{Length ($M$)}\end{tabular} &
\textbf{DIOR} & \textbf{NWPU} & \textbf{SIMD} & \textbf{MAR20} & \textbf{Overall} \\
\midrule
\multirow[c]{3}{*}{middle} & 4  & 0.2505 & 0.4892 & 0.3689 & 0.3012 & 0.3525 \\
                           & 8  & 0.2860 & 0.4770 & 0.3860 & 0.1355 & 0.3211 \\
                           & 16 & \textbf{0.2893} & 0.4773 & 0.3724 & 0.1297 & 0.3172 \\
\midrule
\multirow[c]{3}{*}{end}    & 4  & 0.2837 & 0.5122 & \textbf{0.4095} & \textbf{0.3461} & \textbf{0.3879} \\
                           & 8  & 0.2834 & \textbf{0.5123} & 0.4084 & 0.3427 & 0.3867 \\
                           & 16 & 0.2842 & 0.5116 & 0.4059 & 0.3440 & 0.3864 \\
\bottomrule
\end{tabular}%
}
\end{subtable}
\hfill
\begin{subtable}[H]{0.48\linewidth}
\centering
\setlength{\tabcolsep}{3.5pt}
\renewcommand{\arraystretch}{1.1}
\caption{Effect of data augmentation on average mAP50 with 10 shots.}
\label{tab:coop_aug}
\resizebox{\linewidth}{!}{%
\begin{tabular}{l|cccc|c}
\toprule
\textbf{Augmentation} & \textbf{DIOR} & \textbf{NWPU} & \textbf{SIMD} & \textbf{MAR20} & \textbf{Overall} \\
\midrule
None & \textbf{0.2837} & \textbf{0.5122} & \textbf{0.4095} & 0.3461 & \textbf{0.3879} \\
Random flip & 0.2831 & 0.5060 & 0.4026 & \textbf{0.3474} & 0.3848 \\
Random crop & 0.2596 & 0.5120 & 0.3936 & 0.3204 & 0.3714 \\
\bottomrule
\end{tabular}%
}
\end{subtable}

\end{table}

\end{document}